\documentclass[10pt,letterpaper]{article}
\ifdefined\XeTeXversion
  \InputIfFileExists{local-fonts.tex}{}{}
\else
  \usepackage[T1]{fontenc}
  \usepackage{lmodern}
\fi
\usepackage{r3-preprint}
\newcommand{\PaperTitle}{Revise, Replan, Remember: An Agentic Harness for
Self-Improving Long-Form Audiovisual Storytelling}
\newcommand{\PaperTitleDisplay}{Revise, Replan, Remember: An Agentic Harness for\protect\\
Self-Improving Long-Form Audiovisual Storytelling}
\newcommand{\PaperAuthors}{%
  \PreprintAuthor{Chen Zhao}{1,2}\hspace{0.95em}%
  \PreprintAuthor{Yahui Zhao}{1}\hspace{0.95em}%
  \PreprintAuthor{Hongyu Li}{2}\hspace{0.95em}%
  \PreprintAuthor{Qilong Huang}{2}\hspace{0.95em}%
  \PreprintAuthor{Daqin Chen}{2}\hspace{0.95em}%
  \PreprintAuthor{Zhuoliang Kang}{2}\\[2pt]
  \PreprintAuthor{Xiaoming Wei}{2}\hspace{0.95em}%
  \PreprintAuthor{Ying Tai}{1,*}}

\newcommand{\PreprintLinks}{%
  \PreprintLink{Project Page:}{https://chenzhaonju.github.io/R3Agent/}%
  \PreprintLink{Code:}{https://github.com/NJU-PCALab/R3-Video-Agent}}
  
\title{\PaperTitle}
\hypersetup{pdftitle={\PaperTitle},
  pdfauthor={Chen Zhao, Yahui Zhao, Hongyu Li, Qilong Huang,
    Daqin Chen, Zhuoliang Kang, Xiaoming Wei, Ying Tai}}

\newcommand{\method}{R\textsuperscript{3} Video Agent\xspace}
\newcommand{\revise}{\textup{\textsc{Revise}}\xspace}
\newcommand{\replan}{\textup{\textsc{Replan}}\xspace}
\newcommand{\remember}{\textup{\textsc{Remember}}\xspace}
\newcommand{\retr}{\operatorname{Retrieve}}
\newcommand{\compile}{\operatorname{Compile}}

\newcommand{\append}{\operatorname{Append}}
\newcommand{\select}{\operatorname{Select}}

\providecommand{\RThreeExp}{R\textsuperscript{3} Video Agent}
\providecommand{\RThreeMetricKey}{%
Visual identity consistency (ID), visual craft (Craft), voice consistency (Voice),
audio presentation (Audio), source fidelity (Src), narrative coherence (Narr),
dialogue fidelity (Dlg), audiovisual coherence (AV), dramatic realization (Dram),
emotional credibility (Emo), and thematic payoff (Theme).}

\begin{document}
\PreprintMasthead{\PaperTitleDisplay}{\PaperAuthors}

\begin{PreprintAbstract}
Long-form audiovisual storytelling requires generated shots to convey the actions and dialogue that later events depend on. When a shot omits such information, the agent must decide how to revise the current shot and whether to adapt the remaining story plan. We present \method, an agentic harness that coordinates these decisions through \emph{Revise, Replan, and Remember}. \revise uses audiovisual feedback to revise and regenerate the current shot within a bounded budget. \replan uses the selected audiovisual sequence and its feedback to update the remaining screenplay, shot sequence, timing, and assets while preserving committed shots and respecting the source story's causal structure and creative intent. A shared hierarchical critique interface separates observation of generated media from assessment against production requirements, combining visual evidence, speech verification, and audiovisual consistency checks. \remember records production context, feedback, interventions, and observed outcomes, and retrieves relevant records to guide later revision and replanning within the same story. Together, these operations enable self-improvement during production with fixed generation models. We evaluate \method on our newly constructed LAVStoryBench, demonstrating its effectiveness in improving narrative coherence, audiovisual consistency, and story fidelity in long-form audiovisual storytelling.
\end{PreprintAbstract}



\section{Introduction}
\label{sec:introduction}

\begingroup
\renewcommand{\thefootnote}{*}
\footnotetext{Corresponding author.}
\endgroup

\begin{figure}[t]
    \centering
    \includegraphics[width=\textwidth]{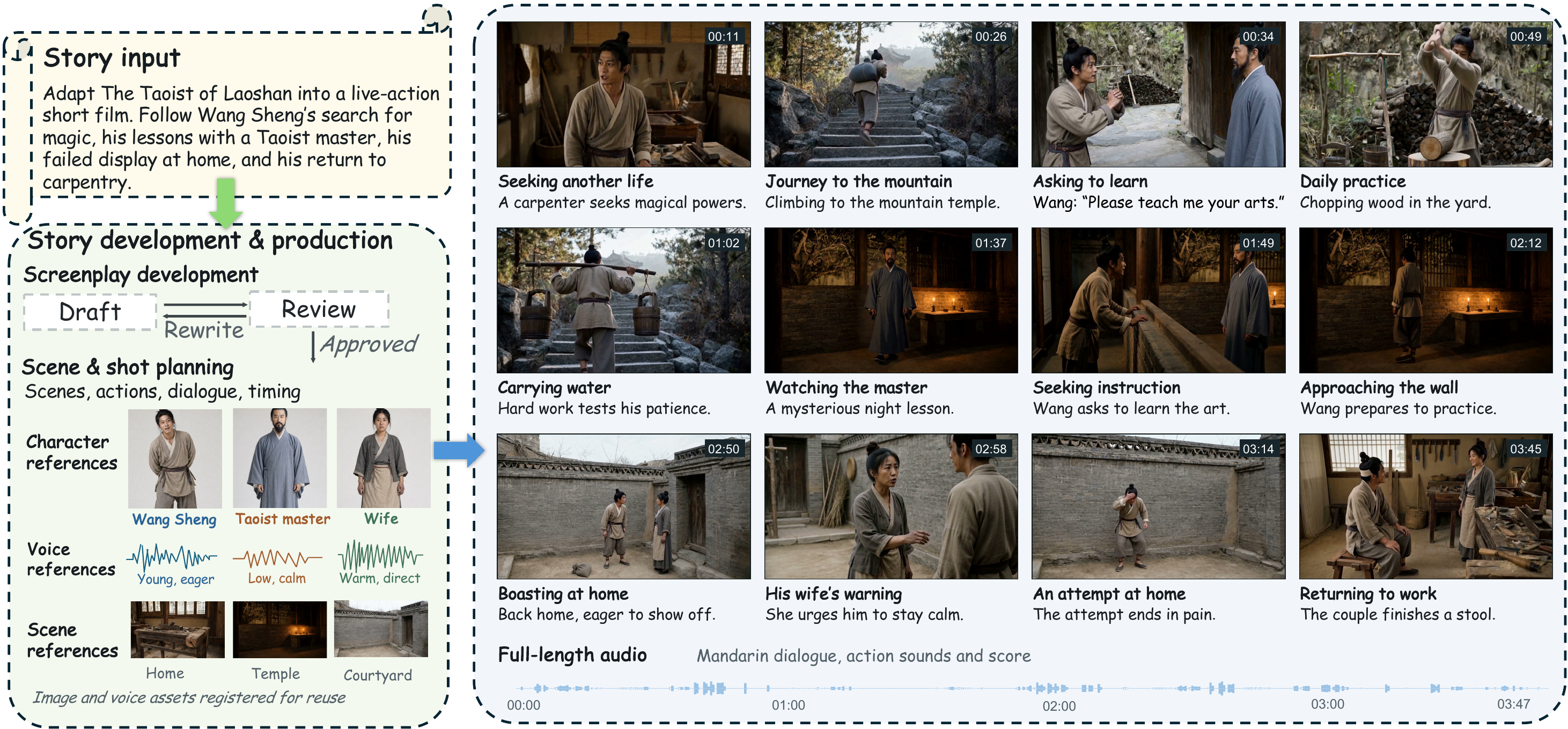}
    \caption{\textbf{Long-form audiovisual storytelling with R$^3$ Video Agent.} Our harness integrates story development and asset preparation with local revision, global replanning, and experience reuse. Selected frames and the audio track illustrate a 31-shot, 3 min 47 s adaptation of \emph{The Taoist of Laoshan}. The agent reuses character, voice, and scene references across shots to support audiovisual continuity.}
      \label{toutu}
\end{figure}

Long-form audiovisual storytelling requires a video agent to convey a sequence of causally related events through actions and dialogue. Later shots depend on information conveyed earlier~\cite{huang2026dramaagent,wang2026mavis,zhao2026temporal,wang2026storyengine}. In the 31-shot adaptation of \emph{The Taoist of Laoshan} shown in Figure~\ref{toutu}, Wang Sheng's request for instruction and his training at the temple set up his later attempt to demonstrate the master's technique at home. During generation, however, a line of dialogue may be truncated, an action may be obscured, or a line may be spoken in the wrong character's voice. When such errors affect information that later events depend on, viewers may struggle to follow the story. The agent must therefore track, throughout production, what the generated images and sound actually convey alongside what the story plan specifies.

\begin{figure}[t]
    \centering
    \includegraphics[width=\textwidth]{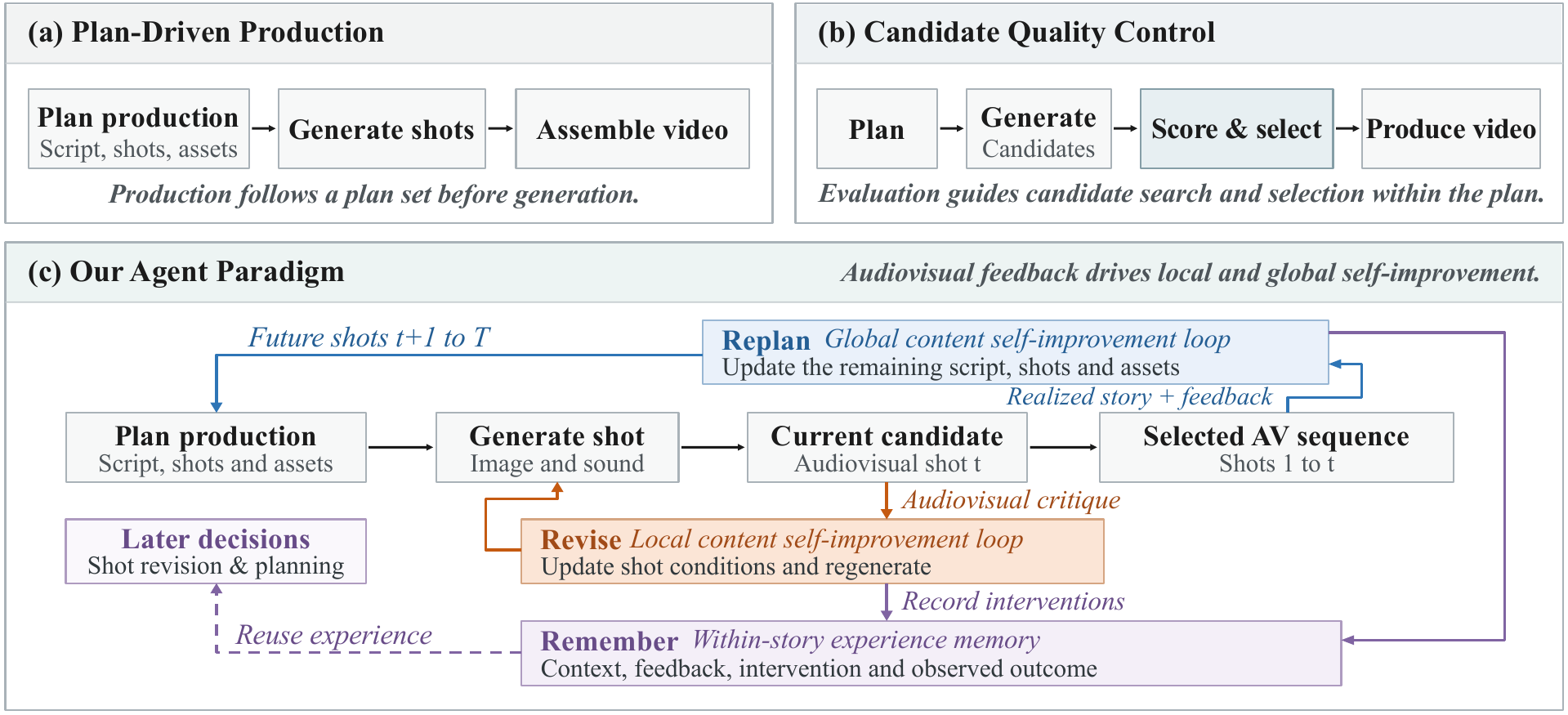}
    \caption{\textbf{Production paradigms for agentic video generation.}
(a) Plan-driven production follows a plan set before generation ~\cite{huang2026vimax,wu2025movieagent}.
(b) Candidate quality control uses evaluation to guide selection within that plan ~\cite{shi2025animaker}.
(c) R$^3$ Video Agent uses audiovisual feedback to revise the current shot and replan the remaining story, while reusing production experience to guide later decisions.}
    \label{fig:motivation}
\end{figure}

Recent work has explored agentic frameworks for long-form video generation. Figure~\ref{fig:motivation} illustrates two production paradigms. In plan-driven production (a), generation follows a plan established in advance~\cite{wu2025movieagent,huang2026vimax}. In candidate quality control (b), evaluation guides candidate selection within the existing plan~\cite{shi2025animaker,huang2024genmac}. In both paradigms, the remaining plan can still call for events that depend on a narrative prerequisite omitted from the generated footage, leaving viewers without the context needed to understand why those events occur. This motivates an agent that uses audiovisual feedback to coordinate current-shot revision with replanning of the remaining story and reuses experience from these interventions to guide later production decisions.

A single omission can require local revision and global replanning. Suppose a shot cuts off a line that tells a character where to find an object. The agent can revise the shot's timing and regenerate it. If the selected footage still leaves the location unclear, the agent can revise the remaining plan to convey that information before the character retrieves the object. Replanning thus depends on what the committed shots convey. It changes how future events are presented while preserving the committed footage and the causal structure and creative intent of the source story.

Production decisions also recur as characters, locations, and actions reappear within a story. For example, a change in framing that made an earlier handover clear can inform how the agent stages a later interaction. To judge whether that experience applies, the agent needs to know the context in which the problem arose, what the feedback identified, what intervention it tried, and what outcome it observed. Retrieving these records when similar conditions recur allows the agent to adapt its decisions over the course of a single story with fixed generation models.

We introduce \method, an agentic harness organized around \emph{Revise, Replan, and Remember}. \revise forms a local content self-improvement loop that uses audiovisual feedback to revise and regenerate the current candidate within a bounded budget. \replan forms a global content self-improvement loop that uses the selected story prefix and its feedback to update the screenplay for the remaining story, including its shot sequence, timing, and assets. Both loops use a hierarchical critique interface that first observes the generated media and then assesses it against the intended requirements. The interface combines visual evidence, speech verification, and audiovisual consistency checks, with a limited number of follow-up queries when the evidence is ambiguous. \remember records the context, feedback, intervention, and observed outcome of each production intervention and retrieves relevant records to guide later decisions. The updated plan guides subsequent generation, and the resulting shots provide new evidence for the next round of revision and replanning. We evaluate the effectiveness of \method through extensive experiments on long-form audiovisual storytelling.

Our contributions are threefold:
\begin{itemize}
   \item An agentic harness for long-form audiovisual storytelling that uses audiovisual feedback to coordinate current-shot revision and story replanning while preserving the source story's causal structure and creative intent.

    \item A hierarchical audiovisual critique interface that separates media observation from target-aware assessment, combining visual evidence, speech verification, and audiovisual consistency checks for revision and replanning.
    
    \item An episodic production memory that records the context, feedback, intervention, and observed outcome of each intervention and retrieves relevant records to guide later revision and replanning within the same story.
\end{itemize}

\section{Related Work}
\label{sec:related}

\subsection{Audiovisual Generation}
\label{sec:rw-av}

Video Diffusion Models adapt image diffusion to video by modeling spatial and temporal dependencies~\cite{ho2022videodiffusion,lu2025does,zhao2026luve,11513016,Zhaowfdiff,zhao2026learning,zhao2025ultrahr,zhang2025gapt,zhao2026spiking,hu2025exploiting,zhao2024cycle,zhao2025learning,zhang2025u,zhang2026probing,zhangrethinking,zhang2025r,zhang2024vocapter}, while Imagen Video uses cascaded generation with spatiotemporal super-resolution~\cite{ho2022imagenvideo}. CogVideoX combines a spatiotemporal VAE with an expert transformer that fuses text and video representations~\cite{yang2025cogvideox}, and Wan provides open diffusion transformer models for conditional video synthesis~\cite{wan2025wan}. VideoPoet uses a decoder-only transformer for autoregressive multimodal generation~\cite{kondratyuk2024videopoet}.
Audiovisual generation also requires sound to align temporally with visible events and dialogue to match the intended speaker. MM-Diffusion couples audio and video denoisers through cross-modal attention~\cite{ruan2023mmdiffusion}, while Movie Gen generates sound effects and music conditioned on video~\cite{polyak2024moviegen}. Ovi jointly generates audio and video using twin diffusion transformer backbones with blockwise cross-modal fusion~\cite{low2025ovi}, and LTX-2 ~\cite{hacohen2026ltx2} links asymmetric audio and video streams through bidirectional cross-attention.

\subsection{Long-form Video Production}
\label{sec:rw-longform}
Long-form video generation must scale to extended sequences while maintaining temporal continuity and cross-shot consistency. StreamingT2V carries short- and long-term context across autoregressively generated chunks~\cite{henschel2025streamingt2v}, and Video-Infinity combines clip parallelism with local and global attention~\cite{tan2024videoinfinity}. LongLive supports interactive prompt changes by refreshing cached states using the generated prefix~\cite{yang2026longlive}. For multi-shot generation, StoryDiffusion animates consistent story images through semantic motion prediction~\cite{zhou2024storydiffusion}, MovieDreamer combines autoregressive prediction of keyframe tokens with diffusion rendering to realize multimodal scripts~\cite{zhao2025moviedreamer}, and StoryMem updates a memory of earlier keyframes to condition subsequent shots~\cite{zhang2025storymem}.
Production frameworks organize narratives into scenes, shots, and assets. MovieAgent coordinates director, scene, and shot decisions through hierarchical multi-agent chain-of-thought planning~\cite{wu2025movieagent}. ViMax combines narrative decomposition and retrieval with dependency-aware visual generation and VLM-based keyframe selection~\cite{huang2026vimax}. AniMaker~\cite{shi2025animaker} uses AniEval to score candidates in the context of neighboring clips and guide MCTS-Gen search before assembling the film and adding voiceovers.

\subsection{Agentic Video Harness}
\label{sec:rw-harness}

Agentic harnesses combine planning, tool use, verification, and memory. Self-Refine iterates on self-feedback~\cite{madaan2023selfrefine}, while Reflexion stores episodic verbal reflections~\cite{shinn2023reflexion}. For video generation, GenMAC revises prompts, layouts, and guidance~\cite{huang2024genmac}, while VISTA combines temporal planning, tournament selection, and multimodal critique for prompt refinement~\cite{long2026vista}. PhysAgent uses simulation and stage-specific checks to repair physical programs~\cite{li2026physagent}. VideoGen-Agent learns tool orchestration through supervised fine-tuning and agentic reinforcement learning~\cite{li2026videogenagent}.
A$^2$RD combines segment refinement, multimodal video memory, and an online database of prompt revisions and their outcomes~\cite{long2026a2rd}. ATAS grounds requests in registered scene geometry and time-indexed observations, using review and state checks to admit new evidence~\cite{wang2026atas}. Cuti Harness supports persistent projects, dependency tracking, validation, and export~\cite{cutiharness2026}. VideoWeaver refines composition and creator skills from execution traces and final-video judgments~\cite{wei2026videoweaver}, while CineForge distills experience across stories into validated policies for individual production stages~\cite{liu2026cineforge}. Video-RSI evolves executable harnesses for video understanding using accuracy and cost as selection criteria~\cite{luo2026videorsi}.
\method uses audiovisual critique to coordinate current-shot revision with updates to the remaining screenplay, shot sequence, timing, and assets.  
Its production memory complements story-state and visual-reference memory by linking interventions to their observed outcomes and associated uncertainty. 

\section{Method}
\label{sec:method}

\subsection{Overall Framework}
\label{sec:state}
\label{sec:backbone}

\begin{figure}[t]
    \centering
    \includegraphics[width=\textwidth]{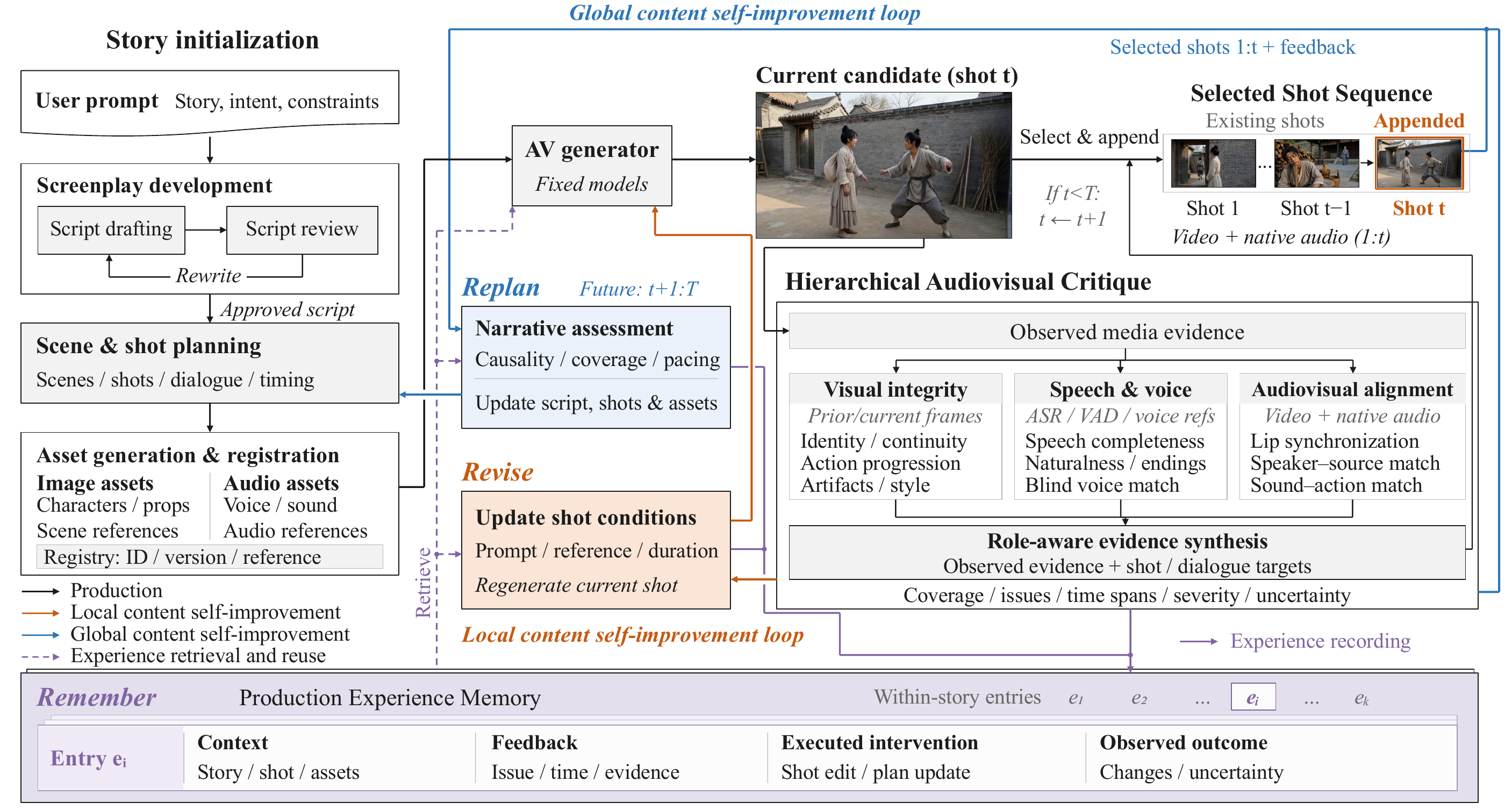}
    \caption{\textbf{Overview of R$^3$ Video Agent.} The framework develops and reviews the screenplay, plans scenes and shots, and registers visual and audio assets. \emph{Revise} forms a \textbf{local content self-improvement loop}, using hierarchical audiovisual critique to refine the current shot. \emph{Replan} forms a \textbf{global content self-improvement loop}, using selected shots and feedback to update ungenerated story plans and assets. \emph{Remember} records context, feedback, executed interventions, and observed outcomes, then retrieves relevant production experience to guide subsequent decisions within the same story.}
    \label{fig:overview}
\end{figure}

As shown in Figure~\ref{fig:overview}, \method coordinates three operations with fixed generation models. \revise uses audiovisual critique to adjust and regenerate the current shot. \replan uses the committed sequence and its reviews to update the remaining screenplay, shots, timing, and assets. \remember links interventions to observed outcomes and retrieves relevant experience for subsequent decisions within the same story.

Given a user specification $u$, the harness develops and reviews a screenplay, plans scenes and shots, and registers reference assets. Each shot specifies its event, actions, dialogue, speakers, duration, references, and narrative prerequisites: information or events needed before dependent actions or exchanges. The protected requirements $\mathcal K$ include key events and causal dependencies, character identities, the ending, explicitly required verbatim dialogue and speaker assignments, and creative constraints. Other screenplay and shot decisions remain editable.

After committing $t$ shots, the state is
\begin{equation}
    X_t=(H_t,P_t,A_t,M_t,B_t),
    \label{eq:state}
\end{equation}
where $H_t$ contains selected audiovisual media and reviews, $P_t$ the remaining screenplay and ordered shot plan, $A_t$ the asset registry, $M_t$ production experience, and $B_t$ remaining generation and final-video duration budgets. The remaining shot count can change after replanning. Local context $\ell_t$ summarizes the most recent selected shot when available; $S_t$ summarizes the full prefix, including observed events and unresolved prerequisites.

\subsection{Hierarchical Audiovisual Critique}
\label{sec:critique}

Three complementary evidence streams inform the critique. Visual observation and blind speech analysis exclude screenplay text. The audiovisual reviewer receives expected dialogue as a separately marked target and describes audible speech before comparing it with that target.

\noindent\textbf{Visual integrity.} The observer examines timestamped silent frames from the candidate and the preceding selected shot when available. Sampling at 4\,fps, including the final frame, supports assessment of actions, identity, continuity, and visual defects. Evidence gaps, including brief actions between samples, remain uncertain rather than being treated as observed omissions.

\noindent\textbf{Speech and voice.} Blind ASR and voice activity detection estimate spoken content and timing. The audiovisual reviewer checks completeness, naturalness, and line endings against the expected dialogue. A separate audio-only comparison matches utterances to neutrally labeled canonical voice references, which are then mapped to speakers. Transcript and voice-attribution findings remain separate.

\noindent\textbf{Audiovisual alignment.} The candidate video and its native audio support checks of lip synchronization, speaker--source binding, and sound--action timing.

At attempt $k$, the director synthesizes these observations against shot target $p$ and verified media facts $r^{(k)}$:
\begin{equation}
    F^{(k)}=\mathcal S\!\left(
    O_{\rm vis}^{(k)},O_{\rm sp}^{(k)},O_{\rm av}^{(k)};
    p,r^{(k)}\right),
    \label{eq:feedback}
\end{equation}
here $r^{(k)}$ includes actual duration and frame count. Feedback retains supporting evidence, severity, time spans, and unresolved findings. For prerequisites established within a shot, the review checks whether they precede their dependent actions. Ambiguous findings may prompt bounded follow-up queries; remaining uncertainty is retained.

A matching transcript can support speech completeness while leaving speaker attribution uncertain. Similarly, visual evidence for an interaction does not establish that its accompanying line was spoken. The director keeps these judgments separate before relating them to the shot requirements. This distinction lets revision target the relevant conditions while preserving uncertainty across modalities. Supporting observations also remain available to global planning, so an intended disclosure or action is not treated as realized solely because it appears in the screenplay.

\subsection{Revise: Local Content Self-Improvement}
\label{sec:revise}

For the next plan item $p$, \revise adjusts visual directions, references, within-shot timing, and total duration. Its event, dialogue, and speakers remain fixed within each local cycle; screenplay changes are handled by \replan. The initial duration can be extended to address truncated dialogue or incomplete actions, subject to feasibility.

Feedback guides the choice of editable generation conditions. An obscured handover can motivate clearer framing or staging while preserving the intended transfer; truncated speech can motivate an earlier onset or a longer take. Subsequent candidates are assessed against the same semantic target, so the planner can check whether the original issue remains and whether the intervention introduced new defects. Retaining earlier takes avoids assuming that the latest attempt improves every aspect of the shot.

Let $q^{(k)}$ describe the current event and open issues, and $F^{(<k)}$ the earlier reviews for this shot. Local planning and generation follow
\begin{equation}
\begin{aligned}
    E^{(k)} &= \retr(M^{(k)},q^{(k)}),\\
    z^{(k)} &= \pi_{\rm local}
        (p,\ell_t,F^{(<k)},A^{(k)},E^{(k)}),\\
    c^{(k)} &= \compile(z^{(k)},p,A_+^{(k)},B^{(k)};\mathcal K),\\
    y^{(k)} &\sim G_\theta(\,\cdot\mid c^{(k)}),
\end{aligned}
\label{eq:generate}
\end{equation}
here $M^{(k)},A^{(k)},B^{(k)}$ are the current memory, registry, and budgets. Proposal $z^{(k)}$ includes the requested timing and duration; $A_+^{(k)}$ is the registry after permitted asset actions. The compiler binds compatible references and validates the proposed duration against generator capabilities and $\mathcal K$. The proposed take and reservations for subsequent shots must fit within the remaining duration budget. Each dispatched take consumes generation budget; only the selected take's actual duration consumes final-video duration budget. Changed conditions are recorded as revisions, and unchanged conditions as resampling.

The loop stops on content acceptance, when further revision is unwarranted or infeasible, or after $K=6$ attempts including the first. The candidate set $\mathcal C$ retains usable, reviewed takes compatible with the current target and budget. If the preceding prefix changes, continuity and prerequisite assessments are refreshed. Selection prioritizes accepted candidates, then applies the recorded issue-category and severity ranking. If none passes, the harness may select a candidate with warnings; an empty $\mathcal C$ stops production and retains the partial result. Otherwise,
\begin{equation}
\begin{aligned}
    (\hat y,\hat F) &= \select(\mathcal C),\\
    H_{t+1} &= \append(H_t,\hat y,\hat F).
\end{aligned}
\label{eq:select}
\end{equation}

The committed item is removed from the remaining portion of $P_t$, its actual duration is deducted, and unresolved findings enter the prefix summary.

\subsection{Replan: Global Content Self-Improvement}
\label{sec:replan}

\replan systematically assesses narrative coverage, causality, continuity, and pacing every three committed shots. Before generating each subsequent shot, the harness also checks the next shot's prerequisites: missing or uncertain information required from the committed prefix triggers an immediate checkpoint. If the shot itself establishes a prerequisite before using it, its planned order is checked and its actual realization is evaluated by the critique.

Using $S_t$, the planner can rewrite non-protected screenplay content and dialogue; insert shots, split or merge ungenerated shots, or remove redundant optional shots; reorder future shots subject to causal dependencies; and adjust durations, dialogue timing, staging, and asset references. These edits must satisfy $\mathcal K$ and preserve committed media and already-dispatched inputs. For example, a truncated line about an object's location can motivate a clarifying exchange before its retrieval. Such a repair remains pending until generated media provide supporting evidence.
Global revision considers how a local failure affects the remaining narrative. The prefix summary separates intended events from supported observations, while the remaining plan identifies where the missing information is needed. Together, they guide the placement of a repair and its coordination with surrounding dialogue, pacing, and references. Edits can span several future shots: an explanatory exchange may require redistributing their durations, while splitting a crowded shot can give its action and dialogue sufficient time without changing protected event dependencies.

At a checkpoint, let $P,S,A,B$ denote the remaining plan, prefix summary, registry, and budgets, and $E_g$ the retrieved experience. With $\mathcal U(P)$ denoting editable content, the update is
\begin{equation}
\begin{aligned}
    (\Delta P,\Delta A)
      &= \pi_{\rm global}(S,\mathcal U(P),A,E_g;\mathcal K,B),\\
    A^+ &= \operatorname{ApplyAssets}(A,\Delta A),\\
    P' &= \mathcal V(P,\Delta P;A^+,\mathcal K,B),
\end{aligned}
\label{eq:replan}
\end{equation}
where permitted asset actions produce the updated asset state $A^+$. The validator explicitly checks protected requirements, causal dependencies, reference compatibility, and remaining generation and duration budgets, including locked requests. A valid $P'$ replaces $P$; otherwise $P$ is retained. Replanning does not replenish existing budgets, and candidates for superseded semantic targets are not reused.

The next shot is reselected and its prerequisites rechecked after the update, allowing inserted repair shots to precede dependent shots. Each generation boundary uses a bounded planning pass, avoiding repeated replanning without new evidence. When no feasible repair is adopted, production continues with explicit warnings if generation remains executable. Missing prerequisites and affected shots remain recorded: later information can support future shots but cannot erase causal-order violations already committed.

\subsection{Remember: Production Experience Memory}
\label{sec:remember}

\remember associates a production problem, its response, and subsequent evidence through an episode
\begin{equation}
    e=(\xi,f,a,o,\eta,\rho),
    \label{eq:episode}
\end{equation}
where $\xi$ is the context, $f$ the feedback, $a$ the proposed and executed intervention, $o$ the observed outcome when available, $\eta$ uncertainty and open issues, and $\rho$ links to media, reviews, and execution records.

Local episodes compare candidates with matching semantic targets under comparable review protocols. A finding is resolved only when later evidence supports its resolution without unresolved findings in the same category. Joint changes are associated with their observed outcome without attributing effects to individual edits. Global episodes record adopted screenplay, shot, timing, or asset changes, then attach observations from affected shots. Accepted edits alone do not establish successful repair; pending and unresolved outcomes retain their status.

Local and global planners retrieve up to three eligible episodes from the current story using contextual token overlap. Retrieved context, interventions, outcomes, and uncertainty guide subsequent decisions; each new candidate still receives its own critique.

The asset registry supplies reusable references, while the prefix summary describes what the selected media convey. Production memory complements them by recording the context of an intervention and its observed outcome. This context helps the planner judge whether an earlier experience applies to a later shot. For example, a framing change that made one handover visible can inform another interaction with similar staging, but its earlier outcome does not guarantee success in the new media. Episodes with persistent or uncertain findings can also indicate limitations of an earlier attempt. Reuse supplies context for a new decision, whose result is observed and recorded separately.

\paragraph{Coupled execution.}
\label{sec:execution}
Algorithm~\ref{alg:r3} connects candidate revision, future-plan adaptation, and experience reuse. Before generating each shot, the harness checks narrative prerequisites and invokes replanning when a periodic checkpoint is due or a relevant gap is detected. The local loop retrieves experience to revise generation conditions and duration, generates candidates within the available budget, and records their critiques. After selection, the harness commits the chosen shot and its review, updates the remaining plan and budgets, and retains unresolved findings for subsequent decisions. The completed plan yields an assembled audiovisual sequence; technical completion and unresolved content findings are reported separately.

\begin{algorithm}[t]
\caption{Story production with \method}
\label{alg:r3}
\begin{algorithmic}[1]
\Require Specification $u$, constraints $\mathcal K$, budgets $B$
\State Initialize $P,A,M$; $H\gets\varnothing$
\While{$P\ne\varnothing$ and execution is feasible}
    \State Refresh prefix summaries and follow-up in $M$
    \State Check the next shot's prerequisites
    \If{a periodic or prerequisite checkpoint is due}
        \State Run \replan using Eq.~\eqref{eq:replan}
    \EndIf
     \State \textbf{if} $P=\varnothing$ \textbf{then break}
    \State Reselect next shot and recheck prerequisites
    \State Prepare $p$ and compatible candidates $\mathcal C$
    \While{another take is warranted and permitted}
        \State Retrieve experience and propose $z^{(k)}$
        \State Apply assets; compile and validate $c^{(k)}$
        \State \textbf{if} no feasible request \textbf{then break}
        \State Generate $y^{(k)}$; charge generation budget
        \State Critique; update $\mathcal C$ and $M$
    \EndWhile
    \State \textbf{if} $\mathcal C=\varnothing$ \textbf{then retain $H$ and break}
    \State Select and commit using Eq.~\eqref{eq:select}
    \State Advance $P$; charge selected actual duration
    \State Update $M$ with commitment and pending findings
\EndWhile
\State \textbf{if} $P=\varnothing$ \textbf{then} assemble $H$
\State Report completion and unresolved findings
\end{algorithmic}
\end{algorithm}

\section{Experiments}
\label{sec:rthree-experiments}

\begin{table}[t]
  \centering
  \caption{\textbf{LAVStoryBench film-level VLM ratings.}
  Higher is better. \textbf{Bold} indicates the highest mean.
  \RThreeMetricKey}
  \label{tab:rthree-bench20-vlm}
  \small
  \setlength{\tabcolsep}{4pt}
  \begin{tabular*}{\textwidth}{@{\extracolsep{\fill}}l*{11}{r}@{}}
    \toprule
    & \multicolumn{2}{c}{Visual} & \multicolumn{2}{c}{Audio} & \multicolumn{7}{c}{Audiovisual} \\
    \cmidrule(lr){2-3}\cmidrule(lr){4-5}\cmidrule(lr){6-12}
    Method & ID & Craft & Voice & Audio & Src & Narr & Dlg & AV & Dram & Emo & Theme \\
    \midrule
    AniMaker~\cite{shi2025animaker} & 79.58 & 80.25 & 77.59 & 73.12 & 74.50 & 71.91 & 66.41 & 64.25 & 70.78 & 69.53 & 75.53 \\
    MovieAgent~\cite{wu2025movieagent} & 83.64 & 82.06 & 86.03 & 80.38 & 79.75 & 75.00 & 76.81 & 71.62 & 76.66 & 76.16 & 79.25 \\
    ViMax~\cite{huang2026vimax} & 82.19 & 81.61 & 90.76 & 91.21 & 88.03 & 84.25 & 86.56 & 77.88 & 84.25 & 84.12 & 87.34 \\
    Cuti-Harness~\cite{cutiharness2026} & 83.56 & 82.00 & 89.65 & 87.76 & 85.03 & 82.75 & 82.47 & 83.41 & 85.59 & 85.62 & 86.16 \\
    \midrule
    \RThreeExp{} & \textbf{88.47} & \textbf{82.17} & \textbf{92.00} & \textbf{92.47} & \textbf{94.75} & \textbf{93.69} & \textbf{93.91} & \textbf{92.84} & \textbf{93.53} & \textbf{92.69} & \textbf{94.00} \\
    
    \bottomrule
  \end{tabular*}
\end{table}

\begin{figure}[t]
    \centering
    \includegraphics[width=\textwidth]{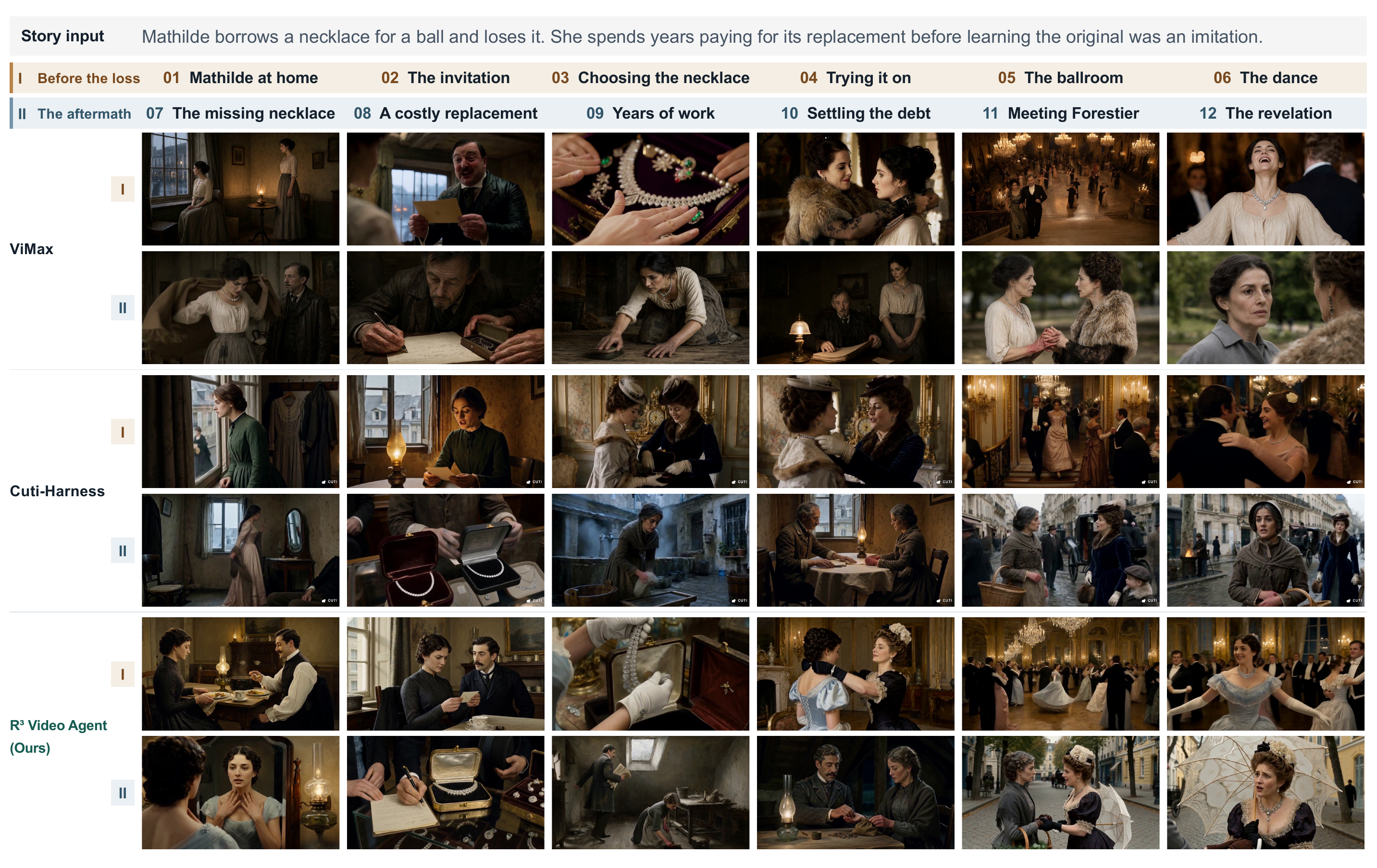}
    \caption{\textbf{Qualitative comparison on \emph{The Necklace}.}
Representative frames from ViMax, Cuti-Harness, and \RThreeExp{}
are aligned by story beat. Each method spans two rows: the events
before the loss (I, beats 01--06) and the aftermath
(II, beats 07--12).}
    \label{fig:compare}
\end{figure}
\begin{table}[t]
  \centering
  \caption{\textbf{Ablation study.}
  Film-level VLM ratings are averaged across selected stories, with the highest mean score highlighted in \textbf{bold}.
  }
  \label{tab:rthree-ablation}
  \small
  \setlength{\tabcolsep}{4pt}
  \begin{tabular*}{\textwidth}{@{\extracolsep{\fill}}l*{11}{r}@{}}
    \toprule
    & \multicolumn{2}{c}{Visual}
    & \multicolumn{2}{c}{Audio}
    & \multicolumn{7}{c}{Audiovisual} \\
    \cmidrule(lr){2-3}\cmidrule(lr){4-5}\cmidrule(lr){6-12}
    Modules & ID & Craft & Voice & Audio & Src & Narr & Dlg & AV & Dram & Emo & Theme \\
    \midrule
    BASE
    & 84.50 & 83.50 & 81.67 & 74.54 & 84.12 & 82.88 & 74.25 & 81.50 & 83.38 & 83.12 & 78.38 \\
    BASE + \textsc{Revise}
    & 86.00 & 83.62 & 85.83 & 83.54 & 88.88 & 88.38 & 79.00 & 78.38 & 87.25 & 85.12 & 87.88 \\
    BASE + \textsc{Revise} + \textsc{Replan}
    & 84.88 & \textbf{84.88} & 87.00 & 87.88 & 92.88 & 91.62 & 87.12 & 87.75 & 90.62 & 89.12 & 91.88 \\
    \RThreeExp{}
    & \textbf{86.62} & 83.62 & \textbf{92.25} & \textbf{92.75} & \textbf{94.12} & \textbf{93.38}
    & \textbf{91.12} & \textbf{93.38} & \textbf{93.12} & \textbf{92.12} & \textbf{93.25} \\
    \bottomrule
  \end{tabular*}
\end{table}
\subsection{Experimental Setup}

We use GLM-5.3-Flash~\cite{glm5team2026glm5} to draft and review the screenplay, plan shots, and decide how to intervene during the production process.
The hierarchical critique uses Doubao Seed 2.0 Pro~\cite{bytedance2026seed2} for visual inspection and Gemini 3.6 Flash~\cite{google2026gemini36flash} for audio and audiovisual inspection.
Qwen-Image-2.1~\cite{qwen2026image21} generates image references, and Qwen3-TTS-12Hz-1.7B~\cite{hu2026qwen3tts} supplies character voice references.
MiniMax-H3~\cite{minimax2026h3} jointly generates each shot's video and native audio from the registered references.

\subsection{Benchmark and Evaluation}

\paragraph{LAVStoryBench.}
LAVStoryBench comprises 20 classic stories from around the world, including \emph{Painted Skin} (China), \emph{Rashomon} (Japan), \emph{The Monkey's Paw} (United Kingdom), \emph{The Necklace} (France), and \emph{Godfather Death} (Germany).
Each input specifies key events, character relationships, four required dialogue exchanges, and an intended ending, while allowing variation in staging.
At least two characters must converse; required exchanges use dialogue, with actions and consequences audiovisually clear.
For all stories, the requested film duration is 150--300\,s.

\paragraph{Film-level judging.}
We conduct separate visual-only, audio-only, and audiovisual 	assessments of each generated film.
Doubao-Seed 2.0 Pro assesses visual identity and production quality using chronologically ordered frames sampled every 2\,s, with denser sampling within 24 uniformly spaced temporal windows.
Gemini 3.6 Flash evaluates both voice consistency and audio presentation using consecutive 30-second mono audio segments.
It further assesses seven narrative and audiovisual dimensions using consecutive 60-second synchronized audiovisual segments.
In each evaluation, the judge receives the inputs in chronological order and assigns one score per dimension to the film as a whole.
The dialogue audit separately checks the semantic content, speaker, and addressee of each required exchange.
We use an absolute 0--100 scoring rubric for evaluation.
For each method and metric reported in Table~\ref{tab:rthree-bench20-vlm}, we first average the corresponding numerical ratings for each film and then compute an equally weighted mean across stories.

\subsection{Baselines}

AniMaker~\cite{shi2025animaker} combines tree-search-inspired clip generation with storytelling-aware candidate selection.
MovieAgent~\cite{wu2025movieagent} coordinates specialized agents through hierarchical scene and shot planning.
ViMax~\cite{huang2026vimax} uses a hierarchical narrative engine and tracks cross-shot dependencies to maintain visual continuity.
Cuti-Harness~\cite{cutiharness2026} employs a plugin-based agent runtime for video planning, generation, and assembly.
For a fair comparison on LAVStoryBench, we standardize the underlying models across all baselines.
We use GLM-5.3-Flash~\cite{glm5team2026glm5} for text editing and agent planning, Gemini 3.6 Flash~\cite{google2026gemini36flash} for multimodal understanding and verification, Qwen-Image-2.1~\cite{qwen2026image21} for keyframe and reference image generation, and MiniMax-H3~\cite{minimax2026h3} for video generation.

\subsection{Quantitative Results}

Table~\ref{tab:rthree-bench20-vlm} reports the raw film-level VLM ratings obtained on LAVStoryBench.
\RThreeExp{} achieves the highest mean scores across all 11 evaluation dimensions.
The largest gains over the strongest baseline in each dimension are observed in narrative coherence (93.69 vs.\ 84.25) and audiovisual coherence (92.84 vs.\ 83.41), corresponding to improvements of 9.44 and 9.43 points, respectively.
Across all seven narrative and audiovisual dimensions, the margins over the strongest competing means range from 6.66 to 9.44 points.
These results indicate that \RThreeExp{} more effectively maintains narrative continuity, faithfully realizes the prescribed story content and dialogue, and coordinates both visual and auditory events throughout the film.
The higher scores in dramatic realization, emotional credibility, and thematic payoff further highlight its ability to convey dramatic developments, character emotions, and story themes, supporting its effectiveness in generating coherent and expressive long-form audiovisual narratives.

\subsection{Qualitative Analysis}

Figure~\ref{fig:compare} highlights two differences in visual
storytelling. When Mathilde discovers the loss (beat~07), ViMax
still shows pearls around her neck, and Cuti-Harness's wider
framing makes the loss less apparent. \RThreeExp{} makes it
explicit with a mirror close-up of Mathilde touching her bare
neck. During repayment (beats 09--10), both baselines show
Mathilde working alone in the selected frames. Our agent
shows her husband carrying papers as she works, then shows
them handling coins together. These examples illustrate how
our agent makes key plot changes and their consequences
clear through visible actions.

\subsection{Ablation Study}
We evaluate three ablated variants on eight randomly selected LAVStoryBench stories: Base (without \textsc{Revise} and \textsc{Replan}), Base + \textsc{Revise}, and Base + \textsc{Revise} + \textsc{Replan}.
The full \RThreeExp{} additionally enables \textsc{Remember}.
As shown in Table~\ref{tab:rthree-ablation}, \textsc{Revise} improves narrative coherence and audio presentation by 5.50 and 9.00 points over Base, respectively.
Adding \textsc{Replan} further improves dialogue fidelity and audiovisual coherence by 8.12 and 9.37 points, respectively.
With \textsc{Remember}, the full system gains another 5.25 points in voice consistency and 5.63 in audiovisual coherence, achieving the highest mean scores on 10 of 11 dimensions.
These results support the benefits of local revision, global replanning, and experience reuse for faithful and coherent long-form audiovisual storytelling.

\section{Conclusion}
\label{sec:conclusion}
We presented \method, an agentic harness for long-form audiovisual storytelling built around \emph{Revise, Replan, and Remember}.
Guided by hierarchical audiovisual critique, it coordinates shot revision, story replanning, and production experience reuse while preserving the source story's causal structure and creative intent, without updating generation models.
Experiments on our LAVStoryBench show improvements in narrative coherence, audiovisual coherence, and fidelity to story requirements.
A remaining limitation is that experience reuse is confined to individual stories, motivating the transfer of production knowledge across stories in future work.

{\small
\bibliographystyle{ieeenat_fullname}
\bibliography{main}
}
\end{document}